\documentclass[10pt,twocolumn,letterpaper]{article}

\usepackage{preprint}

\usepackage{multirow}
\usepackage{placeins}
\usepackage{float} 
\usepackage[T1]{fontenc}
\usepackage[utf8]{inputenc}

\definecolor{linkblue}{rgb}{0.21,0.49,0.74}
\usepackage[breaklinks,colorlinks,allcolors=linkblue]{hyperref}

\title{Few-Shot Transductive Retrieval for Robust MRI Quality Checks}

\author{Krisztian Koos$^{1}$ \quad Iman Zare Estakhraji$^{2}$ \quad Istvan Megyeri$^{1}$ \quad Eszter Katalin Kiss$^{1}$ \quad Noel Dsouza$^{3}$ \\
L\'aszl\'o Rusk\'o$^{1}$ \quad Lehel Ferenczi$^{1}$ \quad R. Marc Lebel$^{4}$ \quad Erhan Bas$^{3}$ \\[8pt]
{\small $^{1}$GE HealthCare, Budapest, Hungary \quad $^{2}$GE HealthCare, San Diego, USA} \\
{\small $^{3}$GE HealthCare, Seattle, USA \quad $^{4}$GE HealthCare, Calgary, Canada} \\[4pt]
{\tt\small Krisztian.Koos@gehealthcare.com}
}

\begin{document}
\maketitle

\begin{abstract}
Reliable MRI quality control (QC) is critical for deploying medical vision models, yet existing approaches---ranging from no-reference image quality scoring to supervised sequence-type classification---show limited robustness under distribution shift and rely heavily on metadata consistency. We revisit MRI QC through the lens of foundation models and the few-shot paradigm. Using an in-domain pretrained model we compare conventional inductive classifiers (MLP probes trained on more than 200k in-domain pseudo-labeled images) with a transductive, image-to-image retrieval framework that requires only a small number of labeled samples from the target distribution. We further extend the evaluation to public pretrained models (VISTA3D, BiomedParse) and validate cross-model generalization on both a large private multi-site dataset and the public PI-CAI prostate MRI dataset.

Our experiments show that few-shot retrieval yields substantial gains on out-of-distribution data, achieving up to 98\% P@1 using as few as 1 to 5 shots per site candidate samples, and outperforming inductive MLPs in most cases. We also demonstrate that complex QC requirements---such as verifying compatibility with downstream models---are best satisfied by combining multiple domain-specific, simple decoders into an ensemble rather than training monolithic classifiers. These results highlight transductive retrieval as a scalable, data-efficient, and site-adaptable paradigm for robust MRI workflow automation.
\end{abstract}

\section{Introduction}
\label{sec:intro}

Foundation Models (FMs) offer scalable visual representations that can be adapted to new tasks with minimal supervision. However, many medical imaging workflows still require that inputs satisfy strict modality- and protocol-specific criteria for downstream models to perform reliably. Automated quality control (QC) is therefore essential for workflow safety, routing, and data curation. Early detection of properties such as pulse sequence, anatomy, or fat-suppression improves robustness and reduces repeated scans and patient callbacks.

Despite its importance, MRI QC lacks standardized benchmarks and flexible baselines. Existing work typically targets narrow formulations---either global image quality scoring \cite{Esteban_2017_PLoSONE_MRIQC} or sequence-type classification \cite{Ali_2024_FrontiersNeuroinform} under controlled conditions---and relies on large supervised datasets. This limits applicability because real clinical workflows often require multiple task-specific QC attributes, some of which (e.g., contrast usage, sequence variants, protocol deviations) are rare and cannot be fully represented in training data. A practical system must support customizable, few-shot, and site-specific QC tasks without retraining large models from scratch.

In this work, we evaluate a range of pretrained models (both in-domain and publicly available medical FMs) for MRI QC tasks, focusing on pulse-sequence and anatomy detection. We compare two paradigms: (1) inductive classifiers trained via small MLPs on frozen backbones, and (2) transductive image-to-image retrieval using only a few labeled examples from the target distribution. We show that simple attribute-specific MLPs can be combined into an accurate ensemble for complex QC rules, while few-shot retrieval achieves significantly higher out-of-distribution (OOD) performance than inductive MLPs trained on large datasets.

In summary, we make the following key contributions:
\begin{itemize}
	\item \textbf{Benchmarks and evaluation:} We construct multiple MRI QC benchmarks and systematically evaluate FM-based approaches across in-domain and OOD datasets.
	\item \textbf{Few-shot retrieval:} We demonstrate that transductive retrieval with a handful of labeled examples consistently improves OOD performance.
	\item \textbf{Task decomposition:} We show that combinations of simple attribute predictors outperform monolithic classifiers for complex QC tasks, reflecting clinically meaningful domain structure.
\end{itemize}

\section{Related Work}
Machine learning is commonly used to filter out poor quality images, however, the performance on data from unseen sites leaves space for improvement \cite{Esteban_2017_PLoSONE_MRIQC}.
It is common to approach the problem from a higher perspective and assign a quality score to the input using deep learning models \cite{Sadri_2020_MedPhys_MRQy,Zukic_2022_MIDL_MIQA,Stepien_2023_EAAI_MRI_IQA}, regardless of the specific effect that reduces the usability of an image, such as noise, motion or metal artifacts.
Deep learning techniques for sequence detection are well studied \cite{Ali_2024_FrontiersNeuroinform,Na_2024_Diagnostics_SelfSupervisedSeqType,Ranjbar_2020_JDI_SequenceType}, and often reach 99\% accuracy, paving the way for clinical research and data management use cases.
Hybrid approaches utilizing structured DICOM tags (specifically image acquisition related parameters) have been shown effective on sequence detection \cite{Miller_2024_AbdomRadiol_DICOMClassifier}.
A recent work highlights the conflicts caused by the myriad of scanners from various manufacturers and variations in imaging practices \cite{Kim_2025_AcadRadiol_BodyMRI_CNN}. They propose pixel-based sequence classification with deep learning to overcome these issues and show that inter-manufacturer distribution shift negatively affects model performance.
One limitation of DICOM tag-based approaches is the noisy nature of weak supervision due to the sheer diversity of protocols and occasional technologist errors that can lead to significantly lower performance on out-of-training-distribution datasets \cite{Kim_2024_JBHI_MultiParametricBodyMRI}. Recent LLM-based approaches aim to solve this by processing free-text series description tags \cite{Kamel_2025_JIIM_LLM_MRI_Metadata}. Recent medical foundation models \cite{Xu_2025_npjDM_3DINO, He_2025_CVPR_VISTA3D} excel in various downstream tasks such as segmentation or classification, often with multimodal capabilities \cite{wang2022medclip, zhang2023biomedclip, zhao2024biomedparse}. In this work we further explore their utilization in challenging quality check scenarios.

\section{Data}
\label{sec:Data}
\begin{figure*}[t]
  \centering
  {\includegraphics[width=\linewidth]{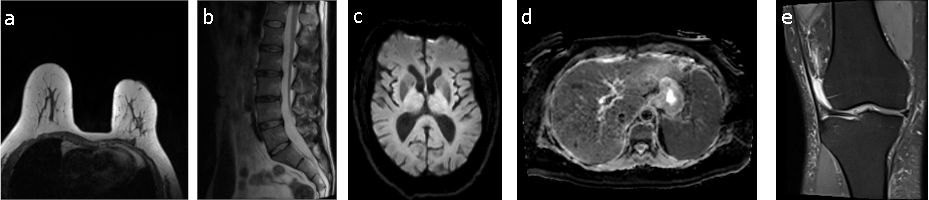}}
  \caption{Example images from the in-domain sequence detection dataset (DS2). The dataset contains images of multiple anatomies and five main pulse sequences. \textbf{a:} T1-weighted image. \textbf{b:} T2-weighted image. \textbf{c:} Diffusion-weighted image (DWI). \textbf{d:} Apparent diffusion coefficient (ADC). \textbf{e:} Proton density weighted image.}
  \label{fig:sequences}
\end{figure*}

We worked with a pool of 523k private image series from 4 different data sources spanning 3 geographical regions. The data contains whole studies that include localizer scans, multiple sequence weightings, and various anatomies, from multiple vendors and machines. We pseudo-labeled the samples based on DICOM tags using the SeriesDescription field. The labeling process is constructed such that labels are only assigned to a sample if it can be reliably determined, and ignored otherwise.
Example images from different anatomies and sequences are shown in Fig.~\ref{fig:sequences}.

\noindent We take subsets of the full dataset to conduct experiments:
\begin{itemize}
	\item \textbf{DS1}: The majority of the dataset is used as a training set for MLP models. The data is further filtered such that a sample is only used in a task if its label can be determined. The available data then ranges from 3000 to approximately 130,000 samples per task (Appendix~\ref{app:num_ds1_samples}). The rest of the data is used as a test set and further split into specialized test sets as described in the following points.
	\item \textbf{DS2} consists of 649 samples designed for the sequence detection task. The selection was performed by favoring (but not enforcing) the top 10 anatomies. For each anatomy, 3 samples are selected as queries, and another 10 as candidates. Due to medical protocols some sequences are not acquired for all anatomies. In such cases the required number of sequences is selected from other anatomies. Having 5 sequences supported, the selection resulted in 150 query and 500 candidate samples. Pseudo-labels were manually checked, and one sample was removed from the candidate set due to incorrect labeling.
	\item \textbf{DS3} is a subset consisting of 20 prostate studies (60 samples). Labels were manually verified.
	\item \textbf{DS4} is a special subset of head/neck, abdominal, and pelvic anatomies and T1/T2 pulse sequences (5425 samples) commonly used in radiation therapy (RT) protocols.
\end{itemize}

\noindent We utilize further datasets from other distributions:

\begin{itemize}
	\item \textbf{DS5}: Private dataset of 666 image series with the same anatomical regions and pulse sequences as DS4. Unlike other datasets it has a larger field of view and higher resolution for RT planning purposes. For fair comparison of the models, the dataset is randomly split into 90 (13.5\%) training and 576 (86.5\%) testing subsets. The split considers the anatomies and data sources such that 5 samples are taken from each combination into the training set.
	\item \textbf{PI-CAI}: public prostate dataset comprising 1500 bi-parametric MRI (bpMRI) exams per patient, including T2-weighted (T2W), high b-value diffusion-weighted imaging (DWI), and apparent diffusion coefficient (ADC) maps, along with annotated prostate and tumor masks and diagnostic labels (benign (1075 cases) vs. malignant (425 cases)). Mask and diagnostic labels are not utilized in this work. Along with DS3, we can test model performance in case of data distribution shift.
\end{itemize}

\section{Methods}
\subsection{Embedding Models}
We pretrained an in-domain model utilizing a 3D vision transformer (3D ViT) \cite{pretrained_model} on a subset of our dataset (DS1) consisting of about 200,000 samples. The training is performed in two stages. In the first stage an image encoder is trained using self-supervised techniques to generate a robust and general vision model. In the second stage contrastive learning is applied on the related medical reports to generate a multimodal model. For inference, the input is resized to 384$\times$384$\times$48, which matches the size used in the second-stage training of the model. During the resize operation the aspect ratio is kept. The embeddings are precomputed without augmentation, which allows efficient training of downstream models.

We utilize public models in our evaluations.
\begin{itemize}
	\item \textbf{BiomedParse} \cite{zhao2024biomedparse}: A 2D multimodal biomedical model trained to jointly conduct segmentation, detection, and recognition. We use the v2 model version that utilizes the BoltzFormer architecture. Input images are resized to 512$\times$512 and the mean embedding representation is taken within a volume.
	\item \textbf{Vista3D} \cite{He_2025_CVPR_VISTA3D}: A 3D vision model trained for both automatic and interactive segmentation on medical images. We use the CT-MR version of the model that has automatic segmentation capabilities. Inputs are resized to 576$\times$576$\times$256 to limit GPU memory consumption.
	\item \textbf{DINOv2} \cite{oquab2023dinov2}: A 2D model trained on natural images using self-supervised learning (non-medical baseline). Inputs are resized to 224$\times$224 to match the resolution used at training time. Embeddings are averaged similarly as for BiomedParse.
\end{itemize}

\subsection{Evaluation Tasks}
\label{sec:evaluation_tasks}
We selected QC tasks that are commonly applicable and important to the RT segmentation algorithm mentioned in DS5. Here, we list and briefly discuss each of the covered tasks.

\noindent \textbf{Sequence:} Pulse sequence (sequence-weighting) detection task. By default, we support 5 main sequences, namely T1, T2, DWI, ADC, and proton density (PD). Some datasets do not contain samples from all sequences. For example, prostate studies (PI-CAI and DS3) contain only T2, DWI, and ADC samples due to the medical protocol. For models trained on these datasets the list of supported classes is adjusted to match.

\noindent \textbf{FatSat:} Binary task to detect whether fat saturation techniques are applied. Covered techniques include spectral fat sat, STIR, SPAIR, and SPIR, and are only applicable to T1 and T2 sequences.

\noindent \textbf{SSFSE:} Detect if the image was taken using SSFSE (binary task), an MRI method that acquires all of k-space for one image slice in a single rapid shot using a long train of spin echoes, making it extremely fast and motion-tolerant at the cost of some resolution and sharpness.

\noindent \textbf{OutPhase:} Out-of-phase acquisition is an MRI technique that captures images at a specific echo time when fat and water signals cancel each other, helping detect fat infiltration or microscopic fat. We consider it as a binary detection task.

\noindent \textbf{Water:} A water-only acquisition is an MRI technique that reconstructs an image using only the signal from water protons while suppressing fat, highlighting tissues with true water content. Binary task.

\noindent \textbf{Anatomy:} A multiclass anatomy detection task. We rely on the BodyPartExamined DICOM tag to label the samples. This tag can take hundreds of values. We analyzed our dataset DS1 and identified 18 classes that had enough samples to reliably train models.

\noindent \textbf{Anatomy grouped:} Multiclass anatomy detection task where some of the classes from the Anatomy task are merged. Our earlier experiments showed that models often confuse anatomies that are close to each other (such as head and brain) or where one is part of another in a hierarchical aspect (such as prostate and pelvis). Head and pelvic anatomies are of interest in DS4 and DS5. To compensate for the model errors and to better handle the lack of hierarchy in the BodyPartExamined tag values, we have grouped head- and pelvis-related anatomies.

\noindent \textbf{Head group:} We define this group by combining brain, head, spine, cspine, neck, and headneck tag values. The task is binary to detect whether the input is of any of these anatomies.

\noindent \textbf{Pelvis group:} Similarly, the pelvis group task is to determine whether the input is of pelvis, prostate, or abdomenpelvis anatomies.

\noindent \textbf{RT eligible:} A binary model to detect if the input is of the same distribution as DS5. In other words, such images are the expected input type to the RT segmentation algorithm described earlier. More specifically, the input should be of T2-weighted sequence, either head or pelvis group, and none of the other discussed categories, including FatSat, SSFSE, OutPhase, and Water.

\noindent \textbf{RT eligible (ensemble):} In the ensemble approach we combine the output of multiple models by a simple decision tree to determine if the input is RT eligible.

\subsection{Classifiers}
We evaluate multiple classifiers of different complexities. The classifiers are applied on top of the precomputed image embeddings.

\paragraph{Image-to-image retrieval.}
In an image-to-image retrieval task a candidate set of images is labeled, and for each sample in a query set we retrieve $k$ samples that are most similar in a latent representation computed by a model. The query set labels are then compared to the labels of the retrieved samples from the candidate set to compute quality metrics. We use rank-weighted accuracy where the weight is $1/\mathrm{rank}$, and $k$ values 1 and 5. $k=1$ works as a nearest neighbor classifier. Embeddings are compared using cosine similarity.

\paragraph{MLP decoders.}
We train Multi-Layer Perceptron (MLP) classifiers using a frozen backbone setup. For each task, we applied a 3-layer MLP attached to different embedding models, with 20\% dropout and ReLU activations, to the CLS token of the backbone, serving as the classification or regression head. All evaluations and comparisons followed a simple probing setup, with the weights of the pretrained vision backbone frozen. We train the models for a maximum of 200 epochs with patience set to 20 for early stopping based on the validation Receiver Operating Characteristic Area Under the Curve (AUC) score. The initial learning rate of $10^{-4}$ is reduced by a factor of 0.5 when the validation score plateaus for 10 epochs. We used the Adam optimizer with a weight decay of $10^{-6}$. The loss function is weighted cross entropy (CE) for multiclass, and binary cross entropy (BCE) with logits for binary problems. The batch size is 128 for models trained on the DS1 dataset. For other models trained in few-shot settings, it is empirically set to 8 to increase the number of total iterations for efficient learning.

\paragraph{Linear decoder.}
We apply a classifier layer directly on the embeddings, without any hidden layers. The training procedure matches the one used with MLPs.

\paragraph{Learning Vector Quantization (LVQ).}
The generalized LVQ method attempts to place $K$ prototypes in the data space to maximize the number of correctly classified samples by assigning the label of the closest prototype. This training method yields competitive classification performance while maintaining high interpretability, as decisions are directly explained by distances to learned prototypes in feature space.

\section{Results}
We develop models for image-based quality checks on MRI images. Such models have the potential to automate workflows. An example use case is to select T2-weighted images from a prostate study (that consists of T2w, DWI, and ADC images), and automatically route them to a segmentation model.

We evaluate model performance on both in-domain and out-of-domain datasets. Furthermore, we compare different classification approaches that offer high domain adaptability on the out-of-domain generalization task. The approaches include retrieval-based and MLP classification. The goal is to find approaches that work well on the DS5 OOD dataset.

\subsection{Decoder Models for Detecting Imaging Properties}
We train MLP decoders using the pretrained, frozen 3D ViT model to predict the anatomy and imaging sequence of the input image covering the tasks described in Sec.~\ref{sec:evaluation_tasks}. The training and test set size for each task depends on the number of available pseudo-labels for a given target. The test set is limited to 10,000 samples and selected uniformly when more is available.

\begin{table}[t]
  \centering
  \begin{tabular}{l c @{\hspace{1em}} c}
    \hline
    \textbf{Task} & \textbf{AUC} & \textbf{Accuracy} \\
    \hline
    Sequence & 99.98 & 99.22 $\pm$ 0.09 \\
    FatSat & 99.14 & 95.59 $\pm$ 0.21 \\
    SSFSE & 99.99 & 99.36 $\pm$ 0.20 \\
    OutPhase & 99.98 & 99.24 $\pm$ 0.29 \\
    Water & 99.86 & 98.68 $\pm$ 0.22 \\
    Anatomy & 98.57 & 81.24 $\pm$ 0.49 \\
    Anatomy grouped & 98.49 & 92.23 $\pm$ 0.38 \\
    RT eligible & 94.51 & 84.24 $\pm$ 0.47 \\
    \hline
  \end{tabular}
  \caption{MLP classification performance across tasks on the DS1 in-domain test set. Accuracy scores generated from 1000 bootstrap runs.}
  \label{tab:mlp_results}
\end{table}

Table~\ref{tab:mlp_results} summarizes the AUC and accuracy scores for the defined classification tasks on the in-domain (DS1) test set. Most binary targets achieve high performance of AUC $>$ 98, with RT eligible being the lowest at 94.51. Considering the amount of training data, the results suggest that the backbone creates useful embeddings and proper classification can be done with a few trainable parameters. Since the experiment is done using pseudo-labels, there is a chance that the model learns incorrect properties that are not related to the imaging properties but only to the pseudo-labels. Testing on datasets with a distribution shift shall clarify the performance of the decoders. The lower accuracy of the Anatomy detection model suggests that this decoder should be calibrated for optimal performance. The setup of a pretrained vision model and MLPs trained on large datasets offers robustness. However, distribution shift is very common in healthcare datasets and might limit the models' performance.

\subsection{Models for Simple or Complex Tasks}
We evaluate the MLP models described in the previous section on the DS5 OOD dataset. MLPs do not utilize the OOD training set and are evaluated on the test subset. Some tasks have no positive or negative samples in the dataset, thus we report accuracy scores.

Table~\ref{tab:mlp_on_ds5} shows that most models have high performance but a noticeable drop due to the distribution shift in the data, such as 94.97 vs. 99.98 for the in-domain test set in the Sequence task. The related confusion matrix (Appendix~\ref{app:ds5_seq_cm}) shows that most mistakes are made on T2 sequences. We suspect that the diverse set of anatomies in this dataset significantly affects the performance of sequence detection. FatSat classification (84.36) might have low performance due to unreliable pseudo-labels, as samples with FatSat failure might still be labeled as positive if DICOM tags indicate the application of the technique, regardless of its effect on the image. The Anatomy model with 18 supported classes performs poorly (41.89). The confusion matrix (Appendix~\ref{app:ds5_bodypart_cm}) indicates that similar anatomies are misclassified, thus the Anatomy grouped target shows much higher performance (93.24). By grouping the anatomies further, even higher performance can be achieved to detect Head group (100) or Pelvis group (98.95). The combination of models discussed so far covers the scope of the RT eligible task. When a monolithic, binary model is trained to detect a combination of criteria, we observe low performance (62.47). Since the individual models performed reasonably well, we simply combine their output with a decision tree-based approach. The resulting RT eligible ensemble model achieves a significantly better accuracy of 93.23. The analysis indicates that simpler, targeted models can better learn medical domain knowledge.

\begin{table}[t]
  \centering
  \begin{tabular}{l @{\hspace{1em}} l @{\hspace{1em}} r}
    \hline
    \textbf{Target} & \textbf{Type} & \textbf{Accuracy} \\
    \hline
    RT eligible & Binary & 62.47 $\pm$ 2.07 \\
    Sequence & Multiclass & 94.97 $\pm$ 0.92 \\
    FatSat & Binary & 84.36 $\pm$ 1.50 \\
    SSFSE & Binary & 96.70 $\pm$ 0.73 \\
    OutPhase & Binary & 95.83 $\pm$ 0.82 \\
    Water & Binary & 98.09 $\pm$ 0.58 \\
    Anatomy & Multiclass & 41.89 $\pm$ 2.04 \\
    Anatomy grouped & Multiclass & 93.24 $\pm$ 1.07 \\
    Head group & Binary & 100.00 $\pm$ 0.00 \\
    Pelvis group & Binary & 98.95 $\pm$ 0.42 \\
    RT eligible (ensemble) & Binary & 93.23 $\pm$ 1.07 \\
    \hline
  \end{tabular}
  \caption{Performance metrics for classification targets on the DS5 OOD test set. Scores generated from 1000 bootstrap runs.}
  \label{tab:mlp_on_ds5}
\end{table}

\subsection{Instance-Adaptive Classification by Retrieval}
Sequence detection is the most important task that could be integrated into many automatic routing and quality control modules. Covering all sequence types in training data is unrealistic as there are too many settings in the devices, or too complex modeling to generate synthetic data. We argue that use cases are simple enough to be solved by a retrieval-based classifier where the operator can define a small set of template (candidate) images that can be used to search similar samples and use them to assign labels to an input image.

\begin{figure}[t]
  \centering
  \includegraphics[width=1.0\linewidth, keepaspectratio]{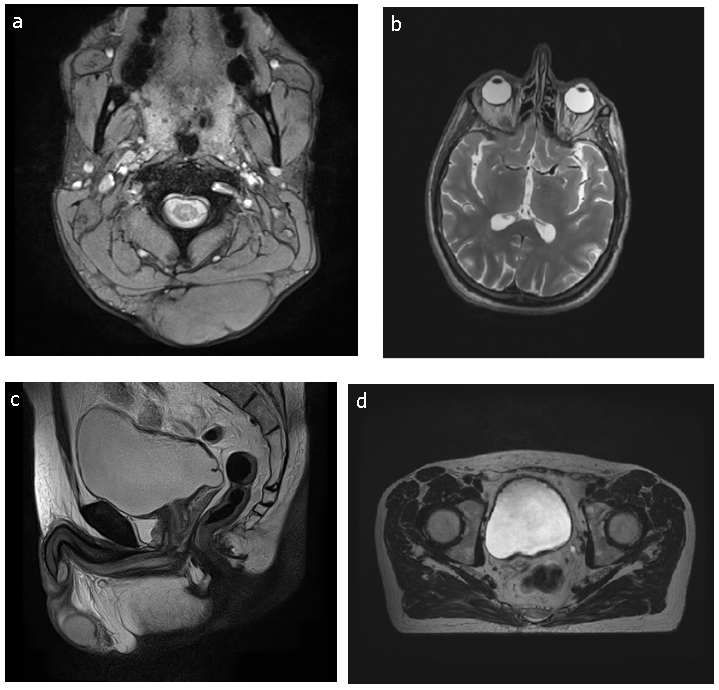}
  \caption{Images highlighting the differences between DS4 and DS5 datasets. \textbf{a:} Head T2 image from DS4. The top-most image in the volume does not contain the eyeballs. \textbf{b:} T2 image from DS5 with larger field of view and head and neck fully covered in the volume. \textbf{c:} Pelvic T2 image from DS4 acquired in the sagittal plane. \textbf{d:} Pelvic T2 image from DS5 acquired in the axial plane and with larger field of view.}
  \label{fig:ds4_ds5_differences}
\end{figure}

\begin{figure*}[t]
  \centering
  \includegraphics[width=0.4\linewidth, keepaspectratio]{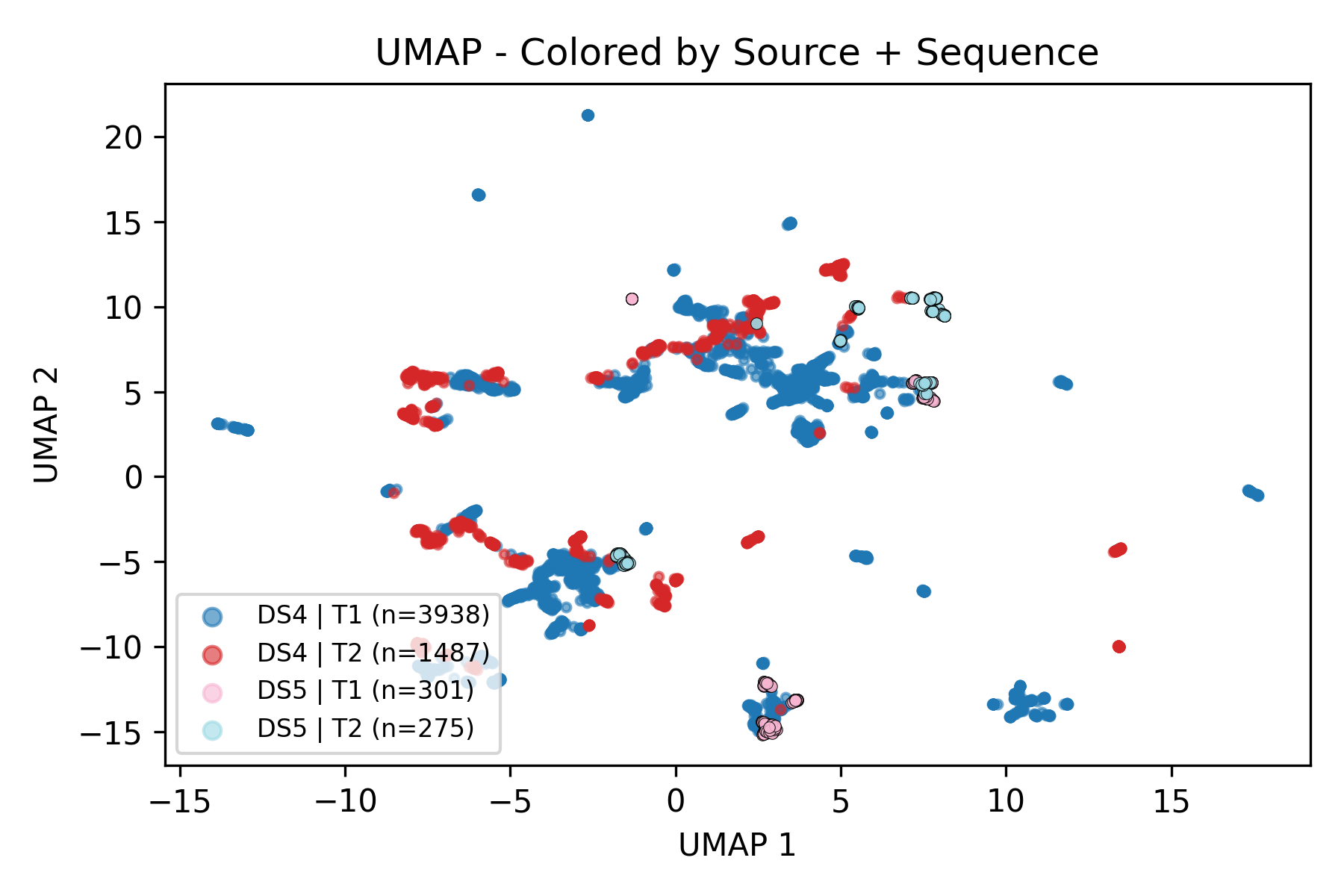}\hspace{0.05\linewidth}
  \includegraphics[width=0.4\linewidth, keepaspectratio]{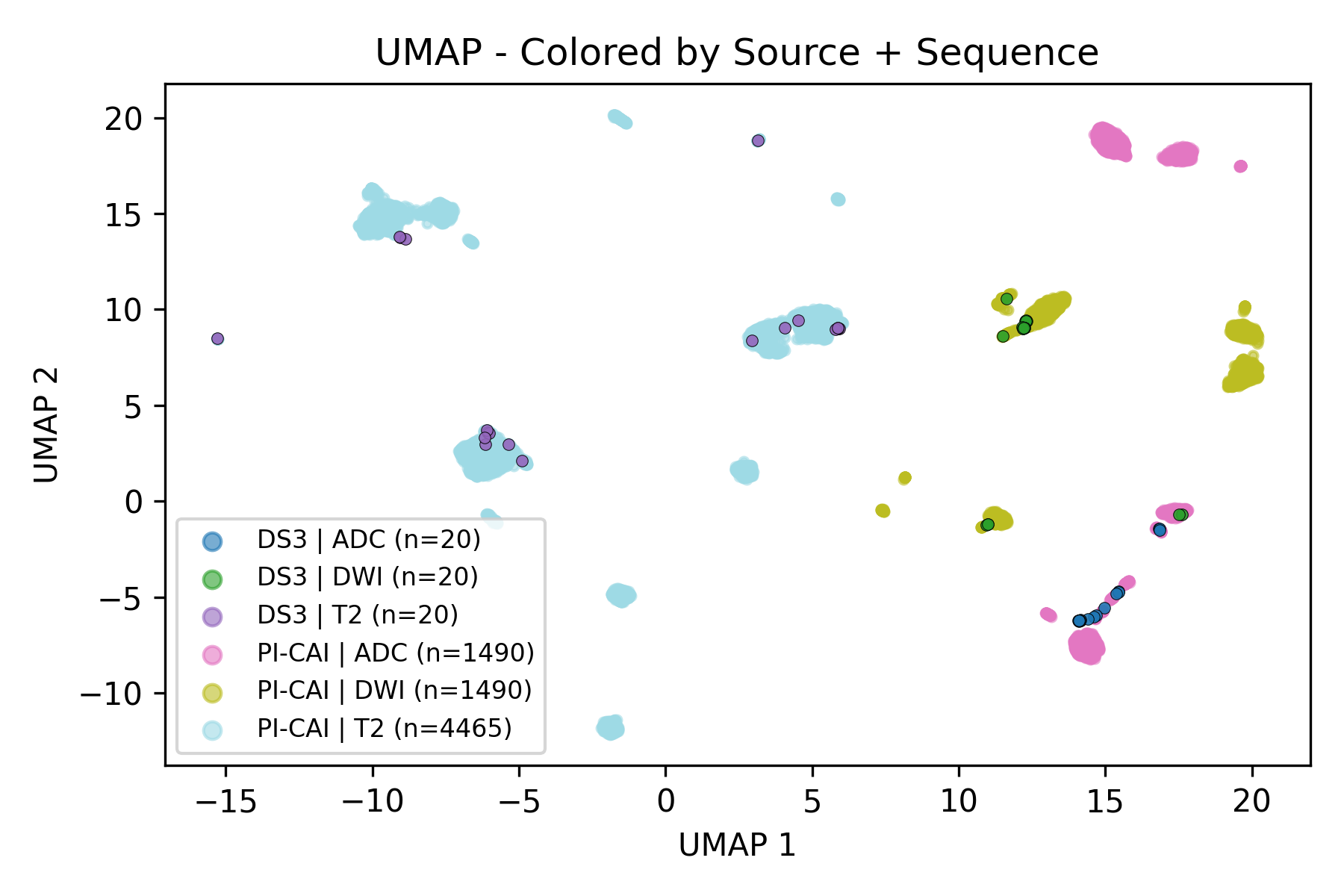}
  \caption{UMAP plots of cross-dataset evaluations using the 3D ViT model. Samples are colored by the combination of dataset and pulse sequence. \textbf{a:} DS4$\rightarrow$DS5. Samples near (7, 5) location pose a significant challenge in classification. \textbf{b:} DS3$\rightarrow$PI-CAI. The distributions of the datasets are similar, which is well captured by a few candidate samples.}
  \label{fig:umap_plots}
\end{figure*}

\begin{table*}[t]
  \centering
  {\small\renewcommand{\arraystretch}{1.1}\setlength{\tabcolsep}{4pt}
	\begin{tabular}{l c l | cc | cc | c}
		\hline
		\textbf{Dataset} & \textbf{\#cls} & \textbf{Embedding}
		& \multicolumn{2}{c|}{\textbf{MLP / Linear}}
		& \multicolumn{2}{c|}{\textbf{Retrieval}}
		& \textbf{LVQ} \\
		& &
		& MLP & Lin
		& $k=1$ & $k=5$
		& \\
		\hline

		\multirow{4}{*}{\begin{tabular}{c} DS2 \\ $\downarrow$ \\ DS2 \end{tabular}}
		& 5 & 3D ViT
		& \underline{\textbf{84.9$\pm$1.0}} & \textbf{83.1$\pm$2.9}
		& 81.3$\pm$2.9 & 80.7$\pm$3.2
		& 73.0$\pm$1.2 \\
		& & BiomedParse
		& \underline{\textbf{80.7$\pm$3.7}} & 73.8$\pm$2.8
		& \textbf{80.0$\pm$3.3} & 78.7$\pm$3.4
		& 59.6$\pm$1.3 \\
		& & Vista3D
		& 74.1$\pm$2.6 & 71.1$\pm$3.0
		& \textbf{75.3$\pm$3.5} & \underline{\textbf{77.3$\pm$3.5}}
		& 42.1$\pm$1.2 \\
		& & DINOv2
		& \underline{\textbf{81.0$\pm$3.0}} & 78.9$\pm$1.5
		& \textbf{80.7$\pm$3.3} & 78.7$\pm$3.4
		& 63.1$\pm$0.7 \\

		\hline
		\multirow{4}{*}{\begin{tabular}{c} DS5 \\ $\downarrow$ \\ DS5 \end{tabular}}
		& 2 & 3D ViT
		& 88.1$\pm$8.1 & 85.8$\pm$10.8
		& \underline{\textbf{98.4$\pm$0.5}} & \textbf{98.3$\pm$0.5}
		& 92.2$\pm$1.6 \\
		& & BiomedParse
		& 91.9$\pm$2.9 & 82.0$\pm$16.4
		& \underline{\textbf{98.1$\pm$0.6}} & \textbf{97.2$\pm$0.7}
		& 92.2$\pm$0.4 \\
		& & Vista3D
		& 88.4$\pm$8.3 & 76.9$\pm$13.7
		& \underline{\textbf{96.9$\pm$0.7}} & \textbf{96.9$\pm$0.8}
		& 77.8$\pm$1.0 \\
		& & DINOv2
		& 90.0$\pm$6.6 & 86.8$\pm$7.6
		& \textbf{99.7$\pm$0.2} & \underline{\textbf{99.8$\pm$0.2}}
		& 96.1$\pm$1.0 \\

		\hline
		\multirow{4}{*}{\begin{tabular}{c} DS4 \\ $\downarrow$ \\ DS5 \end{tabular}}
		& 2 & 3D ViT
		& \underline{\textbf{81.4$\pm$4.4}} & \textbf{76.9$\pm$2.3}
		& 68.9$\pm$2.0 & 67.5$\pm$2.0
		& 50.3$\pm$0.3 \\
		& & BiomedParse
		& \underline{\textbf{82.0$\pm$7.8}} & \textbf{78.6$\pm$1.0}
		& 62.9$\pm$2.0 & 60.1$\pm$2.0
		& 52.3$\pm$0.0 \\
		& & Vista3D
		& \underline{\textbf{66.2$\pm$6.2}} & 52.0$\pm$1.2
		& \textbf{57.5$\pm$2.1} & 53.1$\pm$2.1
		& 52.3$\pm$0.0 \\
		& & DINOv2
		& \textbf{77.2$\pm$4.6} & \underline{\textbf{83.8$\pm$1.7}}
		& 59.6$\pm$2.0 & 58.3$\pm$2.0
		& 52.3$\pm$0.0 \\

		\hline
		\multirow{4}{*}{\begin{tabular}{c} PI-CAI \\ $\downarrow$ \\ PI-CAI \end{tabular}}
		& 3 & 3D ViT
		& 87.3$\pm$6.9 & 78.4$\pm$11.9
		& \textbf{99.6$\pm$0.1} & \underline{\textbf{99.7$\pm$0.1}}
		& 0.2$\pm$0.1 \\
		& & BiomedParse
		& 79.3$\pm$10.7 & 64.2$\pm$21.0
		& \textbf{99.9$\pm$0.0} & \underline{\textbf{99.9$\pm$0.0}}
		& 4.4$\pm$2.1 \\
		& & Vista3D
		& 82.0$\pm$8.4 & 73.7$\pm$12.0
		& \textbf{96.9$\pm$0.2} & \underline{\textbf{97.5$\pm$0.2}}
		& 1.6$\pm$0.9 \\
		& & DINOv2
		& 87.6$\pm$6.0 & 82.7$\pm$7.6
		& \textbf{96.0$\pm$0.2} & \underline{\textbf{96.6$\pm$0.2}}
		& 4.7$\pm$1.3 \\

		\hline
		\multirow{4}{*}{\begin{tabular}{c} DS3 \\ $\downarrow$ \\ PI-CAI \end{tabular}}
		& 3 & 3D ViT
		& 85.9$\pm$11.7 & 80.5$\pm$6.5
		& \underline{\textbf{88.5$\pm$0.4}} & \textbf{88.4$\pm$0.4}
		& 3.5$\pm$0.7 \\
		& & BiomedParse
		& 63.9$\pm$10.2 & 61.1$\pm$14.7
		& \textbf{91.0$\pm$0.3} & \underline{\textbf{91.1$\pm$0.3}}
		& 9.2$\pm$0.1 \\
		& & Vista3D
		& 71.3$\pm$\;5.5 & 73.7$\pm$12.0
		& \textbf{75.3$\pm$0.5} & \underline{\textbf{78.3$\pm$0.5}}
		& 3.7$\pm$0.4 \\
		& & DINOv2
		& 75.3$\pm$13.6 & 78.1$\pm$6.6
		& \textbf{86.1$\pm$0.4} & \underline{\textbf{87.8$\pm$0.4}}
		& 8.1$\pm$0.3 \\

		\hline
	\end{tabular}}
  \caption{Comparison of classifiers using different embeddings. All values are accuracy scores (mean $\pm$ std). Retrieval results correspond to rank-weighted accuracy at $k=1$ and $k=5$, respectively. \textbf{\underline{Best}} and \textbf{second best} are highlighted per row.}
  \label{tab:mlp_vs_retrieval_benchmark}
\end{table*}

In the following experiments we compare different classifiers (Table~\ref{tab:mlp_vs_retrieval_benchmark}). Linear models and MLPs are parametric inductive classifiers that learn explicit decision functions, LVQ learns class prototypes for distance-based inference, while retrieval-based methods perform instance-level, non-parametric classification via similarity search.
For linear and MLP models we apply probability calibration on the outputs based on Youden's J score measured on the validation set. For retrieval, we report rank-weighted accuracy, which makes all classifiers comparable to each other. Linear and MLP results are averaged over 10 runs with different random seeds, while retrieval values are derived from 1000 bootstrap runs.

The experiment on DS2$\rightarrow$DS2 shows that MLP classifiers perform better than retrieval classifiers, except for the Vista3D model. We consider this a challenging task (see example images in Fig.~\ref{fig:sequences}) due to the multi-modal distribution of the dataset: it is rarely possible to collect images of all 5 sequences from the same anatomical groups. The test set is ensured to contain the 10 most represented anatomies, however, the candidate set contains a total of 31 anatomies. In such a setup, inductive MLPs perform slightly better than other methods.

In contrast, the DS5 candidate/train samples are carefully selected to cover the distribution of the query/test set (as described in Sec.~\ref{sec:Data}). Results on DS5$\rightarrow$DS5 show that with only 5 shots (90 samples) the retrieval-based classifiers outperform MLPs using all models. We suspect that MLPs struggle to generalize well in such low-shot settings.

On the DS4$\rightarrow$DS5 task the data distribution is somewhat different between the splits. DS4 is constructed to contain images of the same anatomies and sequences as DS5. However, there are further aspects that still differ, such as field of view or fat suppression techniques applied (Fig.~\ref{fig:ds4_ds5_differences}). Furthermore, images in DS4 are taken for diagnostic purposes, while DS5 is for radiation therapy. The UMAP plot in Fig.~\ref{fig:umap_plots}a also confirms that this cross-dataset evaluation poses significant challenges. In this setting, MLP and linear models perform better than other baselines (except for the linear classifier with Vista3D embeddings).

Results on the PI-CAI$\rightarrow$PI-CAI dataset are generated using 10 studies (50 samples, including 30 T2 and 10-10 ADC and DWI sequences) in the candidate set. For all models, the retrieval-based classifier gives higher accuracy scores than the MLPs. Since the dataset originates from a single source and the images are very similar to each other due to the protocol used, we suspect that retrieval would work reasonably well using even fewer samples in the candidate set. In such cases, when the images in the two sets are similar in multiple aspects, retrieval is expected to give better performance than inductive models in few-shot settings. Finally, when using the prostate subset of the pretraining data (DS3) as the candidate set and evaluating on the PI-CAI dataset (DS3$\rightarrow$PI-CAI), retrieval-based classification gives better scores using all models. Here, the domains of the datasets are closer to each other (Fig.~\ref{fig:umap_plots}b) as both contain prostate studies, thus higher performance is expected compared to the cross-dataset setting in the DS4$\rightarrow$DS5 task.

\subsection{Ablation Studies}

\begin{table}[t]
  \centering
  {\small\setlength{\tabcolsep}{1pt}
	\begin{tabular}{l @{\hspace{1em}} l @{\hspace{1em}} ccc}
		\hline
		\textbf{Classifier} & \textbf{Model} & \textbf{1} & \textbf{3} & \textbf{5} \\
		&  & (18 total) & (54 total) & (90 total) \\
		\hline
		\multirow{4}{*}{MLP}
		& 3D ViT & 58.8 $\pm$ 5.1 & 71.3 $\pm$ 15.2 & 94.3 $\pm$ 1.8 \\
		& BiomedParse & 52.5 $\pm$ 5.2 & 87.1 $\pm$ 14.4 & 94.2 $\pm$ 4.4 \\
		& Vista3D & 54.7 $\pm$ 7.4 & 89.3 $\pm$ 4.3 & 95.0 $\pm$ 2.6 \\
		& DINOv2 & 50.7 $\pm$ 1.4 & 70.1 $\pm$ 22.6 & 95.9 $\pm$ 2.8 \\
		\hline
		\multirow{4}{*}{\begin{tabular}{l} Retrieval \\ $k=1$ \end{tabular}}
		& 3D ViT & \textbf{96.4 $\pm$ 1.9} & \textbf{97.5 $\pm$ 1.1} & \textbf{98.2 $\pm$ 0.8} \\
		& BiomedParse & 94.9 $\pm$ 1.8 & 96.4 $\pm$ 1.4 & 97.1 $\pm$ 1.0 \\
		& Vista3D & 94.5 $\pm$ 2.1 & 96.4 $\pm$ 1.4 & 97.1 $\pm$ 0.8 \\
		& DINOv2 & \underline{\textbf{97.5 $\pm$ 1.9}} & \underline{\textbf{98.7 $\pm$ 0.8}} & \underline{\textbf{99.0 $\pm$ 0.6}} \\
		\hline
	\end{tabular}}
  \caption{Ablation of candidate/train set size on the DS5$\rightarrow$DS5 task (accuracy, mean $\pm$ std). Column headers denote the number of samples used from 18 subgroups of the dataset. Values are averaged across 100 independent data splits.}
  \label{tab:ds5_results}
\end{table}

\begin{table}[t]
  \centering
  {\footnotesize\setlength{\tabcolsep}{1pt}
	\begin{tabular}{l @{\hspace{1em}} lcccc}
		\hline
		\textbf{Classifier} & \textbf{Model} & \textbf{1} & \textbf{10} & \textbf{20} & \textbf{50} \\
		&  & (5 total) & (50 total) & (100 total) & (250 total) \\
		\hline
		\multirow{4}{*}{MLP}
		& 3D ViT & -- & 84.4 $\pm$ 7.6 & 94.9 $\pm$ 4.0 & 99.4 $\pm$ 0.7 \\
		& BiomedParse & -- & 84.9 $\pm$ 8.4 & 78.9 $\pm$ 16.3 & 93.2 $\pm$ 4.6 \\
		& Vista3D & -- & 80.9 $\pm$ 6.4 & 87.9 $\pm$ 8.0 & 97.3 $\pm$ 2.5 \\
		& DINOv2 & -- & 80.7 $\pm$ 9.2 & 90.4 $\pm$ 5.4 & 93.7 $\pm$ 4.3 \\
		\hline
		\multirow{4}{*}{\begin{tabular}{l} Retrieval \\ $k=1$ \end{tabular}}
		& 3D ViT & \underline{\textbf{91.7 $\pm$ 4.2}} & \underline{\textbf{99.6 $\pm$ 1.1}} & \underline{\textbf{99.9 $\pm$ 0.2}} & \underline{\textbf{99.9 $\pm$ 0.0}} \\
		& BiomedParse & \textbf{88.7 $\pm$ 4.7} & \textbf{99.3 $\pm$ 1.2} & \textbf{99.7 $\pm$ 0.1} & \textbf{99.8 $\pm$ 0.1} \\
		& Vista3D & 85.1 $\pm$ 6.9 & 97.5 $\pm$ 2.2 & 98.7 $\pm$ 0.9 & 99.4 $\pm$ 0.2 \\
		& DINOv2 & 87.3 $\pm$ 5.2 & 97.7 $\pm$ 1.1 & 98.7 $\pm$ 0.5 & 99.3 $\pm$ 0.2 \\
		\hline
	\end{tabular}}
  \caption{Ablation of candidate/train set size on the PI-CAI$\rightarrow$PI-CAI task (accuracy, mean $\pm$ std). Column headers denote the number of training studies used. Each study contributes five samples. Values are averaged across 100 independent data splits.}
  \label{tab:num_studies_results}
\end{table}

In the following experiments we test the effect of candidate set size and data splits on the downstream performance on the DS5$\rightarrow$DS5 and PI-CAI$\rightarrow$PI-CAI tasks. The amount of data used in the candidate set depends on the task. In DS5 we identified 18 subgroups (Sec.~\ref{sec:Data}) and test 1, 3, and 5 samples from each (resulting in a total of 18, 54, and 90 samples, respectively). In PI-CAI each study contains 5 samples, and we use 1, 10, 20, and 50 studies (5, 50, 100, and 250 images, respectively). For each dataset size we generate 100 splits using different random seeds. We use MLP and retrieval with $k=1$. Each model is trained once on all splits, and the reported scores are averaged over 100 splits.

On the DS5$\rightarrow$DS5 task (Table~\ref{tab:ds5_results}) the mean MLP performance with 90 samples is higher than the result on a single split from Table~\ref{tab:mlp_vs_retrieval_benchmark} (e.g., 94.3 vs. 88.8 for 3D ViT), indicating the importance of the candidate selection strategy. Retrieval performance is high using minimal samples. For example, retrieval with DINOv2 gives 97.5 accuracy using 18 samples (1 per subgroup) and increases to 99.0 when using 90 samples. MLP decoders need 5 times more data to provide comparable scores (DINOv2 MLP 95.9 vs. retrieval 97.5).

Similar observations can be made on the PI-CAI$\rightarrow$PI-CAI task: retrieval requires far fewer samples to achieve similar classification scores. For example, using the 3D ViT model retrieval requires only 5 samples to achieve 91.7 accuracy, while MLP surpasses it at 100 samples with 94.9.
These results indicate that retrieval-based classification is efficient in low-shot settings when the candidate set can be constructed from the target distribution.

\section{Conclusions}
In this work we investigate how large-scale pretrained models can be used for MRI quality check tasks such as pulse sequence and anatomy classification. We train MLP models and show that combining different, targeted model outputs that better incorporate domain knowledge (such as sequence, FatSat, etc.) is more efficient than training a monolithic model for real-world complex tasks such as RT eligible. We show that model performance drops for OOD scenarios. We apply few-shot retrieval-based classification using minimal data from the target distribution that results in high sequence detection scores. Our ablation studies indicate that the performance of retrieval classifiers remains higher in low-shot settings as well. An important finding is that retrieval is expected to give higher performance only when the query and candidate set distributions properly match, while inductive models generalize better in case of distribution shift.

Our experiments highlight that distribution shift can impact classifier performance and be mitigated with minimal user input. This opens up the possibility for workflow changes where hospitals can define their custom candidate sets for arbitrary classification tasks such as sequence classification and beyond. These models can be used for image routing or quality check purposes. Because retrieval requires only a handful of labeled examples from each site, it enables rapid site adaptation without retraining.

The current work has limitations. Weak supervision from pseudo-labels can be noisy. To mitigate that, we use both human-annotated and pseudo-labeled ground truth. Future work involves exploring robust loss formulations to further mitigate the problem. Furthermore, other use cases might require support for more tasks or extended coverage of classes. We foresee that multimodal models with few-shot adaptation will make such extensions easier or even work in a zero-shot manner.

\section*{Acknowledgments}
We thank Parminder Bhatia and Taha Kass-Hout for insightful discussions.

{
    \small
    \bibliographystyle{ieeenat_fullname}
    \bibliography{mrqc}
}

\appendix
\twocolumn[{%
  \section{Supplementary Materials}\label{app:details}
  \subsection{Details on the DS1 dataset}
  \label{app:num_ds1_samples}
  Fig.~\ref{fig:numdata} shows the number of data samples per task used for training models on the DS1 dataset.
  \begin{center}
    \includegraphics[width=0.7\linewidth]{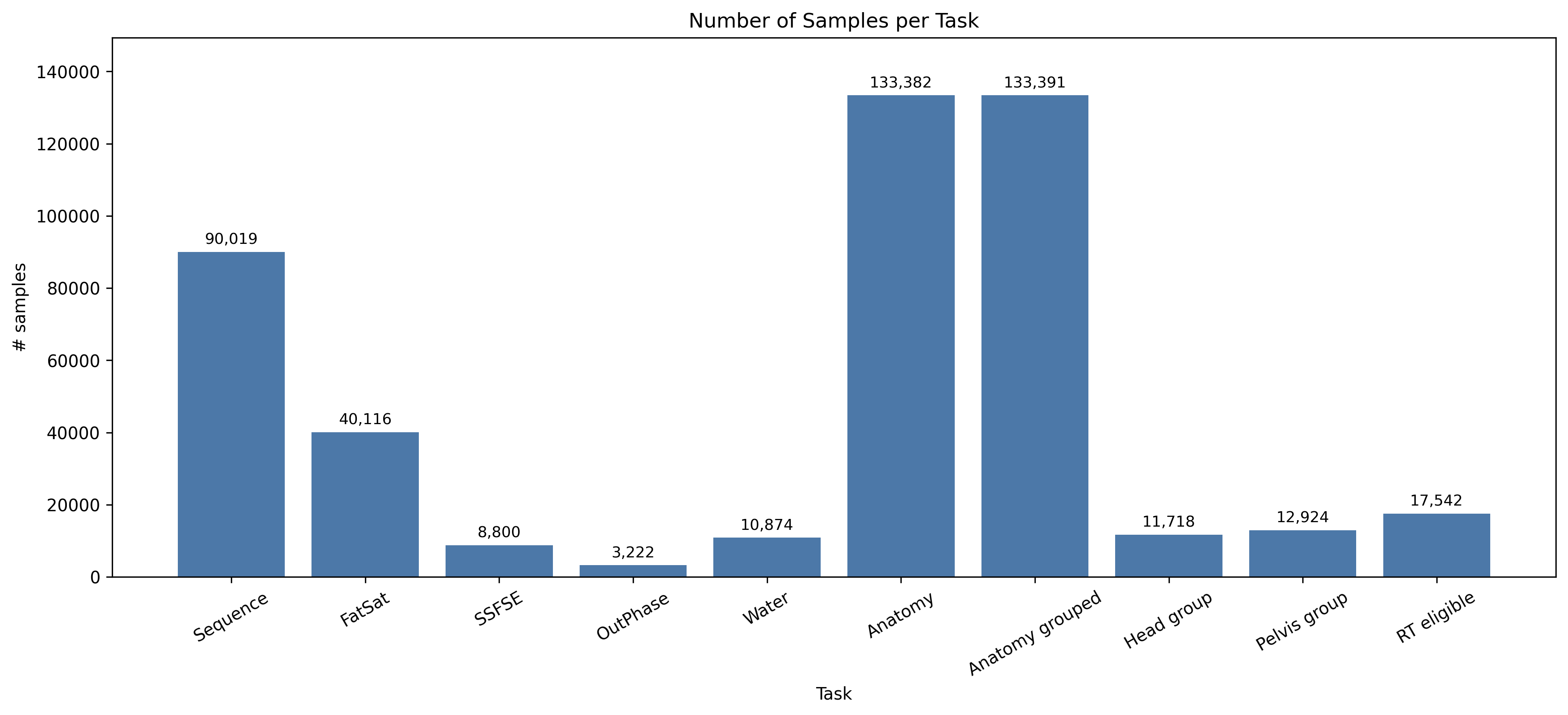}
    \captionof{figure}{Number of training samples per task in the DS1 dataset.}
    \label{fig:numdata}
  \end{center}
  \vspace{6pt}
}]

\subsection{Confusion matrix for sequence detection (MLP trained on DS1, evaluated on DS5)}
\label{app:ds5_seq_cm}

\begin{figure}[H]
  \centering
  {\includegraphics[width=0.7\linewidth]{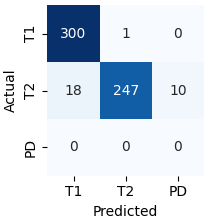}}
  \caption{Confusion matrix for sequence detection of the MLP model trained on DS1 and evaluated on DS5.}
  \label{fig:ds5_seq_cm}
\end{figure}

\subsection{Confusion matrix for anatomy detection (MLP trained on DS1, evaluated on DS5)}
\label{app:ds5_bodypart_cm}

\begin{figure}[H]
  \centering
  {\includegraphics[width=\linewidth]{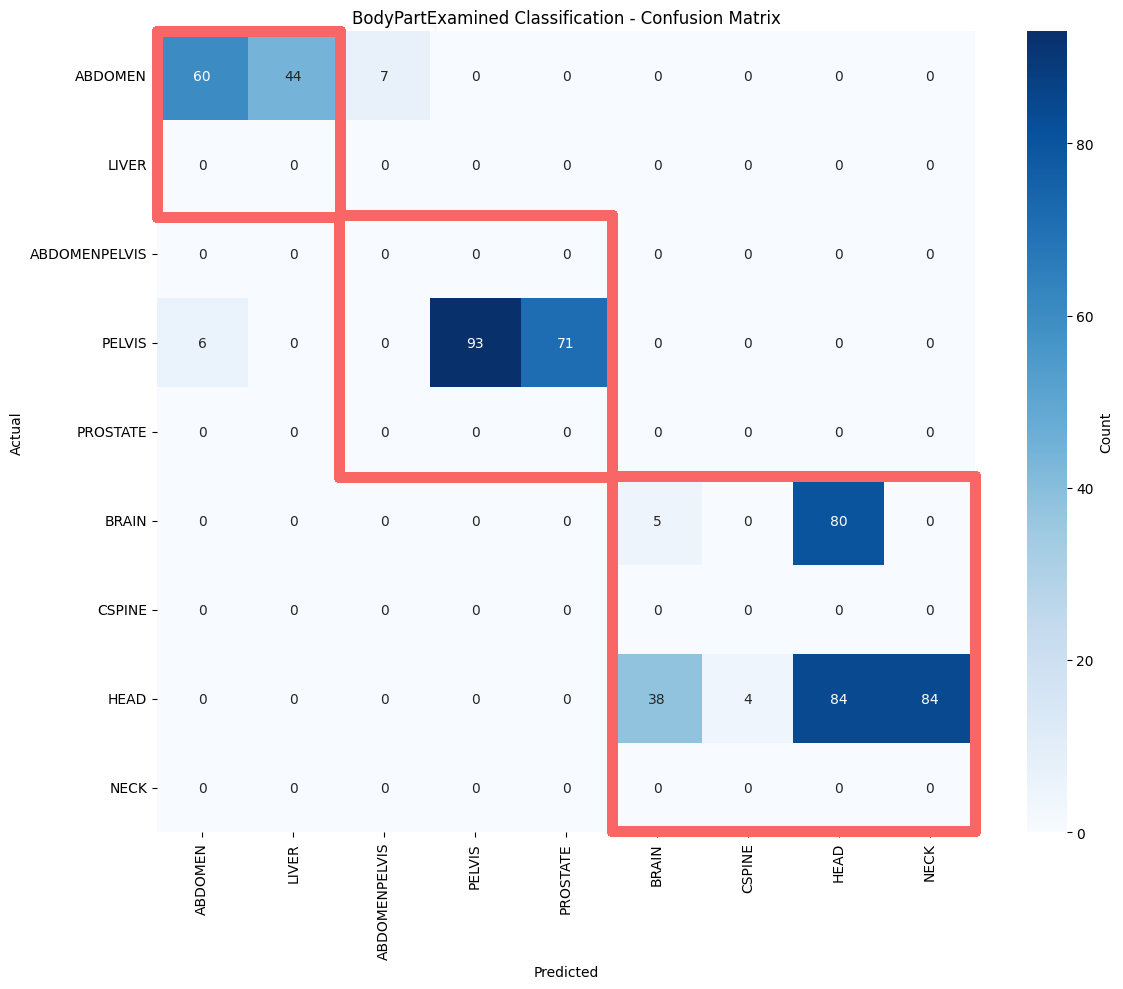}}
  \caption{Confusion matrix for anatomy detection of the MLP model trained on DS1 and evaluated on DS5.}
  \label{fig:ds5_bodypart_cm}
\end{figure}

\end{document}